\def\pname{\textsc{Coda}}

\newcommand{\challenge}[1]{\par\noindent\textit{\ul{#1}}\enskip\ignorespaces}

\documentclass[letterpaper,twocolumn,10pt]{article}
\usepackage{usenix/usenix2019_v3}

\usepackage{tikz}
\usepackage{amsmath}
\usepackage{amssymb}

\usepackage{enumitem}
\usepackage{booktabs}

\usepackage{xcolor}
\usepackage{soul}

\usepackage{booktabs,multirow,makecell}

\usepackage{tabularx}

\usepackage{multirow}

\usepackage[normalem]{ulem}

\usepackage[subtle,sections=normal]{savetrees}
\makeatletter
\newcommand{\kv@headingformat}[1]{%
  \begingroup
    \microtypesetup{tracking=false}%
    \if@st@tight@paragraphs
      \markeverypar{\the\everypar}
    \fi
    \looseness=0\relax
    \if@st@tight@wordspacing
      \@tempdima=\st@wspace@factor pt\relax
      \@tempcnta=\@tempdima
      \spaceskip=\dimexpr\fontdimen2\font*65536/\@tempcnta\relax
        plus\fontdimen3\font minus\fontdimen4\font\relax
    \fi
    #1%
  \endgroup
}
\let\kv@startsection\@startsection
\renewcommand{\@startsection}[6]{%
  \kv@startsection{#1}{#2}{#3}{#4}{#5}{#6\kv@headingformat}%
}
\makeatother

\usepackage{tcolorbox}
\newcounter{takeaway}
\newcommand{\takeawayprefix}{Takeaway~}
\renewcommand{\thetakeaway}{\takeawayprefix\arabic{takeaway}}
\tcbset{takeawaystyle/.style={colback=gray!10, colframe=black,
    boxrule=0.5pt, arc=0pt,
    left=2pt, right=2pt, top=1pt, bottom=1pt,
    before skip=3pt, after skip=3pt}}
\newcommand{\takeawayitemsep}{0.5pt}
\newenvironment{takeaways}{%
  \begin{tcolorbox}[takeawaystyle]%
  \def\takeawaysep{\def\takeawaysep{\par\vspace{\takeawayitemsep}}}%
  \renewcommand{\item}{\takeawaysep\refstepcounter{takeaway}%
    \textbf{\thetakeaway:}\enskip\ignorespaces}%
  \ignorespaces
}{\end{tcolorbox}}

\DeclareRobustCommand*\circleo[1]{\tikz[baseline=(char.base)]{
    \node[shape=circle,draw=black,inner sep=0.5pt,fill=black,text=white,font=\footnotesize\sffamily\bfseries] (char) {#1};}}

\definecolor{circlekcolor}{HTML}{B23D33}
\DeclareRobustCommand*\circlek[1]{\tikz[baseline=(char.base)]{
    \node[shape=circle,draw=circlekcolor,inner sep=0.5pt,fill=circlekcolor,text=white,font=\footnotesize\sffamily\bfseries] (char) {#1};}}
\begin{document}

\date{}

\title{\pname{}: Efficient Long-Context LLM Serving via Lossless KV Cache Offloading}  


\author{
{\rm Yikang Yue$^{1}$, Yuqi Xue$^{1}$, Chen Wang$^{2}$, Alaa Youssef$^{2}$, Jian Huang$^{1}$}\\
$^{1}$University of Illinois Urbana-Champaign \quad $^{2}$IBM Research
}

\maketitle

\begin{abstract}
Long-context LLM inference rapidly exhausts GPU memory capacity as the KV cache grows with sequence length. While KV cache offloading can expand GPU memory capacity using host memory (i.e., hierarchical KV caching), the host-GPU interconnect bandwidth is the bottleneck. To overcome this, existing offloading systems propose to reduce the KV cache loading traffic via lossy sparsity or quantization. However, this can significantly hurt token generation quality.


In this paper, we present \pname{}, an inference engine that co-designs self-speculative decoding with hierarchical KV caching, with the observation that self-speculative decoding with sparse attention can enable efficient, lossless offloading by keeping a small KV subset in GPU memory during drafting, and only loading the full KV cache from host memory once per verification pass. 
To best utilize the host-GPU interconnect link bandwidth with large KV cache transfers while keeping KV pages small for drafting accuracy, we design a log-structured KV cache that organizes GPU memory into large, page-aligned segments for coalesced DMA transfers.
To eliminate bursty KV fetch traffic during verification, \pname{} develops a bandwidth-aware request scheduler that mixes drafting and verifying requests in the same forward pass with balanced GPU compute and KV fetch time.
To hide KV fetch latency with minimal memory overhead, \pname{} further introduces layer-pipelined KV prefetching that overlaps KV fetches and computation at layer granularity.
We implement \pname{} within vLLM and evaluate it across diverse LLMs and long-context workloads on both PCIe-attached H100 NVL GPUs and an NVLink-C2C-based GH200 Superchip.
\pname{} improves the token generation throughput by $1.30\times$--$2.79\times$ on H100 NVL and $2.16\times$--$3.44\times$ on GH200 over vLLM, while outperforming the state-of-the-art lossless KV offloading system by 23\%--48\%.

\end{abstract}

\vspace{-0.6ex}
\section{Introduction}
\vspace{-0.6ex}

Long-context large language model (LLM) serving has become common in modern AI applications.
Frontier models now support context windows of one million tokens~\cite{deepseekai2026deepseekv4,kimiteam2026kimik3openfrontier}, and recent workloads, such as coding agents, computer-use agents, and long-document analysis, often process contexts exceeding 100K tokens~\cite{dan2026swe,aalcr,yuan2026osworld2,zhu2026tracelab}.

As context lengths grow, the KV cache~\cite{pope2023efficiently,kwon2023vllm} grows linearly during autoregressive decoding and quickly exhausts limited GPU memory capacity.
This significantly shrinks the effective batch size and degrades the token generation throughput of LLM serving.
Our profiling (Fig.~\ref{fig:kv_capacity_bound}) reveals that even on recent models with hybrid, memory-efficient attention architectures~\cite{gemmateam2026gemma4,museglimmerteam2026museglimmer30b,qwen38}, lengthening the context from 4K to 128K tokens shrinks the effective batch size by 10.4$\times$--17.7$\times$, causing a 7.0$\times$--16.4$\times$ drop in token generation throughput.

To mitigate this capacity bottleneck, KV cache offloading systems~\cite{sheng2023flexgen,lee2024infinigen,chen2024arkvale,pan2025instattention,sun2025shadowkv,jie2025specache,chen2026retroinfer,zhang2026kvswap} extend the GPU KV cache pool with larger, cheaper host memory, forming a \emph{hierarchical KV cache} across GPU and host memory.
However, hierarchical KV caching suffers from a severe host-GPU interconnect bottleneck: KV cache needs to be fetched from host memory for every generated token via the slow interconnect, stalling GPU computation.
Existing offloading systems work around this bottleneck \textit{at the cost of generation quality}.
Specifically, they load only a sparse subset or a quantized version of the KV cache from host memory to reduce host-to-GPU traffic.
This hurts generation quality because the KV cache they use to generate tokens is either incomplete or imprecise.
This quality degradation becomes increasingly harmful as agents take on long-running tasks where small errors accumulate~\cite{kwa2025measuring,sinha2026illusion}.

Our insight is that \textul{\textit{self-speculative decoding with sparse attention is an ideal fit for hierarchical KV caching}}.
In each decoding iteration, the target model generates a sequence of draft tokens using only a small subset of its KV cache, and then verifies all draft tokens in a single forward pass with full attention, preserving generation quality~\cite{sun2024triforce,sadhukhan2025magicdec,yue2026vegas,zhao2026accelerating}.
With hierarchical KV caching, we can keep only the selected KV cache subset in GPU memory during drafting, which enlarges the effective batch size.
The full KV cache resides in host memory and is loaded only once during verification.
This amortizes the host-to-GPU KV transfer overhead across multiple generated tokens, which provides the opportunity to mitigate the host-GPU interconnect bottleneck.

However, as self-speculative decoding and hierarchical KV caching were originally designed separately for different purposes, combining them together poses two major challenges.

First, speculative decoding's default draft-verify schedule is a poor fit for prefetching KV cache from the host memory.
It executes drafting and verification phase by phase across the entire batch.
Thus, during drafting, all requests only read GPU-resident KV subsets and leave the interconnect nearly idle; during verification, all requests fetch their KV cache from host memory at the same time. 
This causes bursty KV cache loading traffic that leaves the host-GPU interconnect poorly utilized, which fails to mitigate the interconnect bottleneck.

Second, the sparse attention mechanism in self-speculative decoding favors small KV cache page sizes, which conflict with the large DMA transfer sizes needed to saturate the host-GPU interconnect bandwidth.
On the one hand, because sparse attention selects KV cache at page granularity, enlarging the page size mixes unimportant tokens into the selected pages and degrades the drafting accuracy.
On the other hand, copying small KV cache pages incurs fragmented DMA transfers that severely underutilize the host-GPU link bandwidth. 

In this paper, we develop \pname{}, an LLM serving system that co-designs self-speculative decoding with hierarchical KV caching for efficient, lossless long-context serving.




First, \pname{} introduces a \textit{log-structured KV cache} to decouple the fine-grained KV page size used by sparse attention from the coarse-grained unit used for memory management and host-to-GPU transfers.
Inspired by log-structured file systems, \pname{} organizes the GPU KV cache pool into large, page-aligned \textit{KV segments}, such that KV cache pages fetched from the host can be written sequentially to free KV segments via coalesced DMA copies, while keeping KV pages small for drafting accuracy.
\pname{} introduces new metadata structures to manage KV segments (e.g., free, full, and partial segment lists), while reusing the KV page metadata of existing LLM inference systems such as vLLM~\cite{kwon2023vllm} (e.g., page IDs, reference counts, and hashes for prefix caching).

Based on these metadata structures, \pname{} introduces a KV page allocation policy that packs pages into the most utilized partial segments first to minimize fragmentation, preserving free segments for large DMA transfers.
Besides regular segment (de)allocation, \pname{} introduces a new \textit{segment recycling} operation, which migrates valid KV pages into other segments to recycle the emptied segment.
This operation facilitates segment compaction and minimizes fragmentation due to KV page evictions during double-buffered KV page prefetching, where we need to retain some pages selected for future drafting and evict other pages after verification.

Second, to mitigate bursty KV cache loading traffic, we develop a \textit{bandwidth-aware request scheduler} that spreads KV fetch traffic over the entire draft-verify iteration rather than fetching all requests' KV cache at once.
\pname{} adopts a \textit{mixed draft-verify schedule}~\cite{zhao2026accelerating} that batches drafting and verifying requests in the same mixed draft-verify step.
To balance GPU compute time and KV fetch time in each step, we formulate the scheduling problem as a longest-processing-time-first (LPT) problem~\cite{graham1969bounds}, which treats each verifying request's net fetch time (KV fetch time minus extra verification compute) as the cost of a job and a step's total net fetch time as its load, effectively minimizing the exposed KV fetch time.
To guide the scheduler, we develop a lightweight step latency model and a drafting accuracy model to estimate the compute time, KV fetch time, and acceptance rate.
At runtime, the scheduler is triggered when a new request is admitted, a request finishes, or periodically (every 256 mixed draft-verify steps by default).
It runs off the critical path to jointly adjust each request's sparsity ratio, the draft length, and the mixed draft-verify schedule to maximize token generation throughput.

Third, we enable double-buffered, \textit{layer-pipelined KV prefetching} to hide KV fetch latency with minimal prefetch buffer size.
Within each step, \pname{} prefetches the next layer's KV cache into one buffer while the GPU computes the current layer from the other.
Prefetching at layer granularity requires a much smaller buffer than prefetching all layers upfront at step granularity (e.g., 820\,MiB vs.\ 6.4\,GiB as discussed in \S\ref{sec:design:layer_pipeline}), preserving GPU memory for larger batch sizes.
Once a layer finishes computation, \pname{} migrates the newly selected KV pages (retained for future drafting) from the buffer into other KV segments via segment recycling.



We implement \pname{} in vLLM~\cite{kwon2023vllm} with 23K lines of Python and 4.2K lines of C++ code.
We evaluate \pname{} on both PCIe-attached NVIDIA H100 NVL GPUs~\cite{nvidia_h100} and an NVLink-C2C-attached GH200 Superchip~\cite{nvidia2025gh200}.
We evaluate dense and Mixture-of-Experts (MoE) models with hybrid attention (Qwen3.8-27B~\cite{qwen38}, Gemma-4-26B~\cite{gemmateam2026gemma4}, and Muse-30B~\cite{museglimmerteam2026museglimmer30b}) on long-context reasoning (AA-LCR~\cite{aalcr}) and agentic workloads (SWE-Bench~\cite{dan2026swe} Pro and OSWorld 2.0~\cite{yuan2026osworld2}).
Our evaluation shows that \pname{} losslessly improves the token generation throughput of LLM inference by  1.30$\times$--2.79$\times$ compared to vLLM and outperforms the state-of-the-art lossless hierarchical KV caching system by 23\%--48\%.
With higher GPU compute power and faster host-GPU interconnect on GH200, \pname{} further achieves a 2.16$\times$--3.44$\times$ speedup over vLLM.
We summarize our contributions as follows:
\begin{itemize}[leftmargin=*,nosep]
    \item We develop \pname{}, an LLM serving system that co-designs self-speculative decoding with hierarchical KV caching across host and GPU memory to maximize token generation throughput for lossless long-context serving.
    \item We design a log-structured KV cache that manages small KV pages within large, page-aligned KV segments, coalescing fragmented host-to-GPU transfers into large DMA copies while keeping pages small for drafting accuracy.
    \item We develop a bandwidth-aware request scheduler that spreads the KV fetch traffic over time to best utilize the host-GPU link and overlap GPU compute and KV transfer.
    \item We develop layer-pipelined KV cache prefetching to enable double-buffered KV prefetching at layer granularity with minimal GPU memory overhead.
    \item We implement \pname{} in vLLM~\cite{kwon2023vllm} and demonstrate substantial performance gains for long-context workloads on both PCIe- and NVLink-attached GPU platforms.
\end{itemize}

\vspace{-1ex}
\section{Background and Motivation}
\vspace{-0.2ex}

\subsection{LLM Inference and KV Cache Bottleneck}
\vspace{-0.2ex}

\noindent
\textbf{LLM inference and KV cache.}
Transformer-based large language models (LLMs) generate tokens autoregressively, with each new token depending on all preceding tokens due to the attention mechanism~\cite{attn}.
Since the attention keys and values of preceding tokens remain unchanged when generating a new token, they are stored in GPU memory as the \emph{KV cache}~\cite{pope2023efficiently}.
Serving a request thus involves two phases: a \emph{prefill} phase, which processes all prompt tokens in parallel and builds their KV cache, followed by a \emph{decoding} phase, which generates one output token at a time, reading the KV cache and appending the new token's keys and values to it.

As in-flight requests hold their KV cache in GPU memory, the memory available for the KV cache bounds how many requests an engine can batch and serve concurrently, and thus its throughput.
To use this memory efficiently, modern serving engines allocate KV cache on demand in fixed-size pages~\cite{kwon2023vllm}, reducing memory fragmentation.

\begin{figure}[t]
    \centering
    \includegraphics[width=0.99\linewidth]{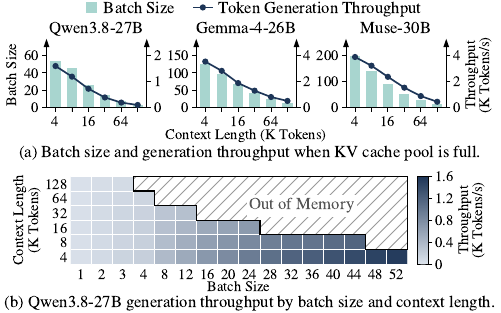}
    \vspace{-2.4ex}
    \caption{Token generation throughput under various context lengths and batch sizes. (a) Longer contexts enlarge the KV cache of each request, so fewer requests fit in the GPU and throughput drops. (b) Smaller batch sizes reduce throughput more than longer contexts do. See \S\ref{sec:eval:setup} for the setup.}
    \label{fig:kv_capacity_bound}
    \vspace{-2ex}
\end{figure}

\noindent\textbf{KV cache capacity bottleneck.}
Frontier models now support context windows of up to one million tokens~\cite{deepseekai2026deepseekv4,kimiteam2026kimik3openfrontier}, and recent applications, such as coding agents, often use contexts of over 100K tokens~\cite{zhu2026tracelab}.
Such long contexts significantly reduce the token generation throughput because the KV cache of each request grows with its context, limiting how many requests fit in GPU memory (i.e., the effective batch size).
Although recent models adopt efficient attention architectures to reduce the KV cache footprint~\cite{gemmateam2026gemma4,museglimmerteam2026museglimmer30b,qwen38}, the throughput loss remains significant.
As shown in Fig.~\ref{fig:kv_capacity_bound}, increasing the context from 4K to 128K tokens reduces the batch size by 10.4$\times$ to 17.7$\times$ across the three models, which is the main driver of the 7.0$\times$ to 16.4$\times$ drop in generation throughput.

\vspace{-0.8ex}
\subsection{Limitations of KV Cache Offloading}
\vspace{-0.2ex}


To mitigate the KV cache capacity bottleneck, KV cache offloading systems~\cite{sheng2023flexgen,lee2024infinigen,chen2024arkvale,pan2025instattention,sun2025shadowkv,jie2025specache,chen2026retroinfer,zhang2026kvswap} expand the GPU KV cache pool with larger, cheaper host memory, forming a \textit{hierarchical KV cache} across GPU and host memories.\footnote{In the remainder of this paper, ``KV cache offloading systems'' refer to systems that offload the KV cache of running requests, not prefix caching systems that offload the KV cache to reuse it across requests~\cite{vllm2026offloading,sglang2025hicache,liu2025lmcache,xie2026strata}.}


However, long-context LLM decoding is already bound by reading the KV cache from GPU HBM.
Since the host-GPU interconnect has much lower bandwidth than HBM, it inevitably becomes the performance bottleneck for hierarchical KV caching,
as every decoding iteration must fetch the full KV cache from host memory.
For example, unidirectional host-GPU bandwidth is only 64~GB/s over PCIe5x16~\cite{pcisig2019pcie5} (61$\times$ lower than H100 NVL's 3.9~TB/s HBM~\cite{nvidia_h100}), and even with NVLink-C2C on Grace Hopper~\cite{nvidia2025gh200} and Vera Rubin~\cite{nvidia2026verarubin}, it remains 9$\times$ and 43$\times$ lower than GPU HBM, respectively.

To work around this interconnect bandwidth bottleneck, existing KV cache offloading systems have to reduce the KV loading traffic \textul{\textit{at the cost of generation quality}}: instead of loading the full KV cache from host memory, they load only a subset of the KV cache predicted to be important, or a quantized version of the KV cache.
The quality degradation becomes more harmful as agents take on longer tasks~\cite{kwa2025measuring}, where small errors accumulate across steps~\cite{sinha2026illusion}.






\vspace{-1ex}
\subsection{Opportunity: Speculative Decoding with Hierarchical KV Caching}
\label{sec:background:selfspec}
\vspace{-0.2ex}



Speculative decoding~\cite{chen2023accelerating,leviathan2023fast,xia2023speculative} accelerates LLM inference losslessly (i.e., preserving the model's output distribution) and has become a backbone technique in modern LLM serving systems~\cite{leviathan2024lookingback,cheng2026dspark}.
In each decoding iteration (also called a \textit{draft-verify} iteration), a lightweight drafter proposes $\gamma$ draft tokens, and the target model verifies all of them in a single forward pass.
The number of tokens decoded per iteration (accepted draft tokens plus a corrected/bonus token) is called the \emph{acceptance length}.
Because the target model reads its weights and KV cache from HBM only once per verification pass, with a long acceptance length, \textul{\textit{speculative decoding amortizes the HBM traffic across multiple decoded tokens}}.


\begin{figure}[t]
    \centering
    \includegraphics[width=0.99\linewidth]{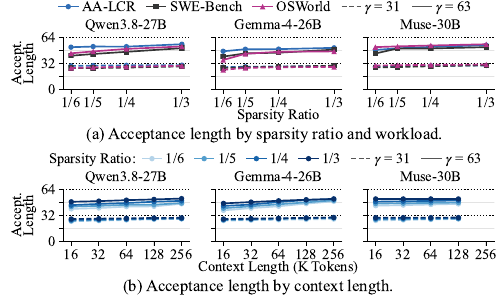}
    \vspace{-2.4ex}
    \caption{The state-of-the-art self-speculative decoding with sparse attention achieves long acceptance lengths across models and workloads, and these lengths increase slightly with context length. In (b), Muse-30B has no 256K point because its context window is 128K tokens.}
    \label{fig:moti_high_acc}
    \vspace{-2ex}
\end{figure}

\vspace{0.2em}
\noindent\textbf{Amortizing KV cache loading traffic with speculative decoding.}
Our insight is that the same amortization principle can tackle the host-GPU interconnect bottleneck.
The drafter can draft tokens using only GPU-resident KV cache, which is much smaller than the target model's full KV cache and hence enables larger batch sizes.
Each draft-verify iteration loads the full KV cache from host memory only once for verification, amortizing the transfer overhead over all generated tokens.

To fully bridge the bandwidth gap between HBM and the host-GPU interconnect, the acceptance length should be close to the ratio of HBM bandwidth to host-GPU interconnect bandwidth (e.g., 61$\times$ for an H100 NVL GPU), so that the amortized cost of loading KV cache from the host matches the cost of reading it from HBM.
Standard speculative decoding with separate drafters falls short: state-of-the-art drafters such as DFlash~\cite{chen2026dflash,cheng2026dspark} achieve an average acceptance length of at most 9, which is insufficient for bridging the bandwidth gap.

\noindent\textbf{Our approach: self-speculative decoding with hierarchical KV caching.}
We find that self-speculative decoding with sparse attention~\cite{sadhukhan2025magicdec,sun2024triforce,yue2026vegas,zhao2026accelerating} is an ideal fit for hierarchical KV caching.
State-of-the-art methods~\cite{yue2026vegas,zhao2026accelerating} draft tokens with the target model itself while restricting its attention to use a sparse subset of the KV cache, selected once per draft-verify iteration.
Because attention is naturally sparse~\cite{zhang2023h2o}, the drafter closely approximates the target model and achieves much longer acceptance lengths than using separate drafters.
With self-speculative decoding, we only need to keep the selected KV subset on the GPU during drafting, which enlarges the effective batch size, and the evicted KV cache only needs to be loaded from host memory once during verification.

As shown in Fig.~\ref{fig:moti_high_acc}, with a $1/3$ sparsity ratio (i.e., the sparse subset used during drafting is 33\% of the full KV cache) and draft length $\gamma=63$ (i.e., drafting 63 tokens per decoding iteration), the state-of-the-art (SOTA) method Vegas~\cite{yue2026vegas} accepts 48 tokens per iteration on average, and slightly more at longer contexts, as the number of important tokens grows sublinearly with context length~\cite{nawrot2026sparse}.
This amortizes host-to-GPU KV loading traffic by $48/(2/3)=72\times$, a factor large enough to bridge the $61\times$ PCIe bandwidth gap on H100 NVL.
In the remainder of this paper, we use the sparse attention method in Vegas unless otherwise specified.

\vspace{-0.8ex}
\subsection{Research Challenges}
\label{sec:moti:challenges}
\vspace{-0.2ex}

While self-speculative decoding with hierarchical KV caching is promising in theory, realizing its benefits in practice presents two major challenges.

\begin{figure}[t]
    \centering
    \includegraphics[width=0.93\linewidth]{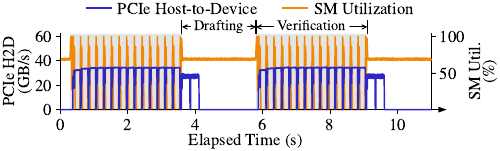}
    \vspace{-2.5ex}
    \caption{Host-to-device (H2D) bandwidth and SM utilization over time in vLLM with KV cache offloading. Under vLLM's draft-verify schedule, verification (shaded) is bound by KV cache transfers, leaving SMs underutilized, while drafting leaves PCIe nearly idle. KV cache page size is 16\,KiB.}

\label{fig:pcie_sync}
\end{figure}

\challenge{(1) The default draft-verify schedule of speculative decoding causes bursty KV cache transfers, leaving the host-GPU interconnect poorly utilized.}
In standard speculative decoding, drafting and verification execute phase by phase across the entire batch: in each draft-verify iteration, the drafter first generates several draft tokens for every request, and the target model then verifies the draft tokens of all requests in a single forward pass.
This schedule is designed for the case where the drafter and the target model are different models.

However, this schedule is a poor fit for hierarchical KV caching.
During drafting, only GPU-resident KV subsets are used, leaving the host-GPU link idle; during verification, all requests must fetch their evicted KV cache from host memory at once, causing bursty host-to-GPU traffic.
As shown in Fig.~\ref{fig:pcie_sync}, the host-GPU interconnect sits nearly idle throughout drafting, whereas during verification the GPU stalls waiting for KV transfers, inflating verification latency by 3.5$\times$ over its GPU compute-only time.\footnote{Prefetching during drafting helps little, as GPU memory is better spent serving more requests or retaining larger KV subsets for drafting accuracy, leaving minimal space for prefetch buffers. The experiment in Fig.~\ref{fig:pcie_sync} already uses best-effort prefetching whenever there is free space in GPU memory.}
Consequently, the token generation throughput can fall below that of GPU-only serving, defeating the purpose of hierarchical KV caching.


\begin{figure}[t]
    \centering
    \includegraphics[width=0.98\linewidth]{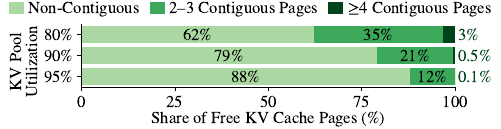}
    \vspace{-3ex}
\caption{Contiguity of free pages in the GPU KV cache pool under the default allocation policy.
Free pages are grouped by the length of the free-page range that contains them.
Most free pages are non-contiguous when the pool is highly utilized.
This is consistent across models and serving setups.}
    \vspace{-2ex}
    \label{fig:free_page_contig}
\end{figure}

\begin{figure}[t]
    \centering
    \includegraphics[width=0.98\linewidth]{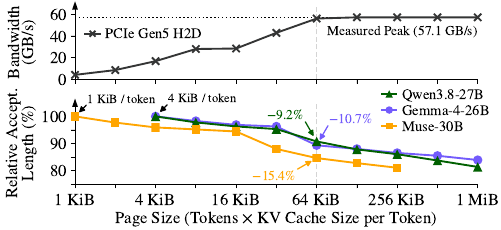}
    \vspace{-3ex}
    \caption{H2D transfer bandwidth (top) and acceptance length (bottom) under different page sizes.
    A larger page size improves transfer bandwidth but reduces the acceptance length when drafting with sparse attention.
    KV cache sizes are per layer, and acceptance length is relative to single-token pages.}
    \label{fig:page_size_tradeoff}
\end{figure}

\challenge{(2) Sparse attention favors small KV cache pages, making host-to-GPU transfers fragmented.}
Even though the host-GPU interconnect is busy during verification, its bandwidth is still severely underutilized (Fig.~\ref{fig:pcie_sync}) due to fragmented DMA transfers.
This is because the GPU KV cache pool becomes severely fragmented (Fig.~\ref{fig:free_page_contig}) under high pool utilization with the default KV page allocation policy of today's LLM inference engines~\cite{kwon2023vllm,zheng2024sglang}.
Hence, when loading evicted KV cache pages for verification, they are forced to be copied into non-contiguous destination pages.
This incurs small, fragmented DMA transfers that cannot fully utilize the link bandwidth.

One way to mitigate this fragmentation is to increase the KV cache page size so that each DMA transfer is large enough.
However, sparse attention favors small KV cache pages: because it selects KV cache at page granularity, larger pages mix unimportant tokens into the selected pages,
reducing the acceptance length.
Fig.~\ref{fig:page_size_tradeoff} illustrates this trade-off: reaching PCIe5x16's peak bandwidth of 57\,GB/s requires pages of at least 64\,KiB; however, 64\,KiB pages reduce the acceptance length across the three models by 9\%--15\% compared to single-token pages, cutting generation throughput by 7\%--13\% (\S\ref{sec:eval:ablation}).
This tension worsens if the per-token KV cache size is smaller (e.g., under tensor parallelism or with a lower-precision KV cache), since a page holds more tokens, or if the interconnect is faster (e.g., Grace Hopper's NVLink-C2C), which requires even larger transfer sizes to reach peak bandwidth.

\vspace{-1ex}
\section{Design and Implementation}
\label{sec:design}
\vspace{-0.5ex}





\subsection{\pname{} Overview}
\vspace{-0.2ex}


\begin{figure}[t]
    \centering
    \includegraphics[width=0.93\linewidth]{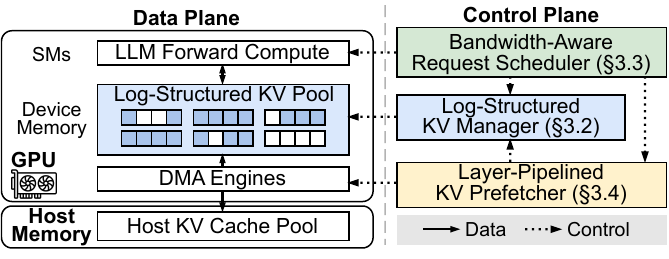}
    \vspace{-3.2ex}
    \caption{System architecture of \pname{}.}
    \label{fig:overview}
\end{figure}

\begin{figure}[t]
    \centering
    \includegraphics[width=0.98\linewidth]{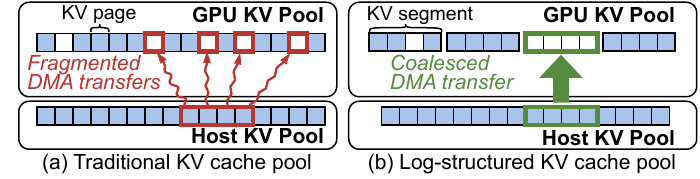}
        \vspace{-3.2ex}
\caption{\pname{}'s log-structured GPU KV pool enables coalesced DMA transfers of KV cache from the host memory.}
    \label{fig:logkv_overview}
    \vspace{-2ex}
\end{figure}

We design \pname{}, an LLM inference system that co-designs self-speculative decoding with hierarchical KV caching to accelerate long-context LLM serving. 
We show the system architecture of \pname{} in Fig.~\ref{fig:overview}. 

First, to avoid fragmented DMA transfers
(Challenge (2) in \S\ref{sec:moti:challenges}), we design a \textit{log-structured KV cache} (\S\ref{sec:design:kvsys}).
\pname{} divides the GPU KV cache pool into large, page-aligned \textit{KV segments}.
KV cache pages fetched from the host can be written sequentially to free KV segments via coalesced DMA copies.

Second, to mitigate bursty KV transfers (Challenge (1) in \S\ref{sec:moti:challenges}), we redesign the draft-verify schedule of self-speculative decoding with \textit{bandwidth-aware request scheduling} (\S\ref{sec:design:schedule}).
In the same forward pass, we schedule some requests to draft and some to verify, spreading KV fetch traffic over multiple forward passes rather than fetching all requests' KV cache at once.
Guided by a lightweight cost model, the scheduler co-schedules drafting, verification, and KV prefetching to keep the host-GPU link busy while avoiding bandwidth contention.

Third, to hide KV loading latency without reserving large prefetch buffers, we develop \textit{layer-pipelined KV prefetching} (\S\ref{sec:design:layer_pipeline}).
Instead of loading all layers' KV cache upfront, we prefetch only the next layer's KV cache while the GPU computes the current layer, requiring free KV segments for just one layer at a time.
Meanwhile, \pname{} \textit{recycles} the previous layer's segments to best utilize the GPU memory.
\vspace{-1ex}
\subsection{Log-Structured KV Cache}
\label{sec:design:kvsys}
\vspace{-0.2ex}

\begin{figure}[t]
    \centering
    \includegraphics[width=0.98\linewidth]{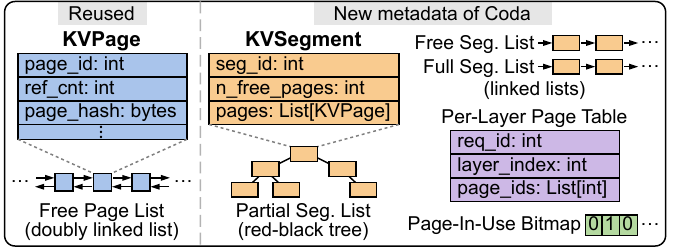}
    \vspace{-2.4ex}
    \caption{Metadata of \pname{}'s GPU KV pool. \pname{} reuses the page metadata of existing serving systems, such as the doubly linked list of free pages in vLLM~\cite{kwon2023vllm} (shown here) or the radix tree in SGLang~\cite{zheng2024sglang}.}
    \label{fig:logkv_metadata}
    \vspace{-3ex}
\end{figure}

The log-structured KV cache of \pname{} aims to achieve three goals.
First, it should reduce GPU KV cache pool fragmentation to create contiguous destination buffers for large DMA transfers, while keeping KV pages small for sparse attention.
Second, it should be compatible with the standard features in today's LLM inference stack, such as prefix caching~\cite{kwon2023vllm}.
Third, it should incur minimal runtime overhead.

Our core idea is to decouple the algorithmic KV page size used by sparse attention from the system-level KV block size used for memory management and host-to-GPU transfers.
As shown in Fig.~\ref{fig:logkv_overview}, we organize the GPU KV cache pool into page-aligned \textit{KV segments}.
Each segment consists of multiple KV pages.
In this way, fragmented page-size DMA transfers can be coalesced into segment-sized transfers.

We introduce new metadata structures (Fig.~\ref{fig:logkv_metadata}) and functions (Table~\ref{tab:logkv_api}) to manage KV segments.
We discuss them below.

\begin{table}[t]
    \centering
    \caption{\pname{}'s KV cache management functions.}
    \label{tab:logkv_api}
    \footnotesize
    \setlength{\tabcolsep}{2pt}
    \begin{tabularx}{\linewidth}{@{}l>{\raggedright\arraybackslash}X@{}}
        \specialrule{\heavyrulewidth}{0pt}{0.75pt}
        \textbf{Function} & \textbf{Description} \\
        \specialrule{\lightrulewidth}{0pt}{0.5pt}
        \texttt{alloc\_pages(count: int)} & Allocate \texttt{count} KV pages. \\
        \texttt{alloc\_segments(count: int)} & Allocate \texttt{count} KV segments. \\
        \texttt{free\_pages(pages: list[KVPage])} & Free the KV pages in \texttt{pages}. \\
        \begin{tabular}[c]{@{}l@{}}\texttt{free\_segments(}\\[-2pt]\texttt{\ \ segs: list[KVSegment])}\end{tabular} & \begin{tabular}[t]{@{}l@{}}Free the KV segments in \texttt{segs}.\end{tabular} \\
        \begin{tabular}[t]{@{}l@{}}\texttt{recycle\_segments(}\\[-2pt]\texttt{\ \ srcs: list[KVSegment])}\end{tabular} & \begin{tabular}[t]{@{}l@{}}Migrate valid KV pages from \texttt{srcs}\\[-2pt]to other segments and free \texttt{srcs}\end{tabular} \\[-2.5pt]
        \bottomrule
    \end{tabularx}
    \vspace{-3ex}
\end{table}

\noindent
\textbf{KV segment metadata.}
For each KV segment, \pname{} maintains its metadata, including segment ID, number of free pages, and its KV pages.
\pname{} organizes all segments into three lists: a \textit{free segment list}, a \textit{full segment list}, and a \textit{partial segment list}.
The free segment list tracks unallocated segments for segment allocation, while the full segment list tracks completely occupied segments.
The partial segment list contains allocated segments that are not full.
It is implemented as a red-black tree ordered by free page count to support $O(1)$ lookup of both the most and least utilized segments.
This allows page allocation to fill available slots in the most utilized segments first to reduce fragmentation, while segment compaction can find the least utilized segments to reclaim.

\noindent
\textbf{KV page metadata.}
\pname{} retains the per-page metadata in existing LLM inference systems~\cite{kwon2023vllm}, including the page ID for indexing as well as the reference count and hash for prefix caching.
Although page allocation in \pname{} will use the free and partial segment lists, we still maintain the free page list as it is used by existing systems for prefix caching.

Instead of using a single per-request page table shared across all layers as in existing systems~\cite{kwon2023vllm},
\pname{} introduces \textit{per-layer} page tables to allocate KV pages at layer granularity for layer-pipelined prefetching (\S\ref{sec:design:layer_pipeline}).
Since attention runs layer by layer, our log-structured KV cache requires no changes to upper-level paged attention kernels or prefix caching.

\noindent
\textbf{KV page allocation.}
\pname{} provides the same KV page (de)allocation interface as a traditional KV cache manager.
To allocate a page, it looks up the partial segment list to find a free page in a segment.
If the list is empty, it triggers a segment allocation and then allocates a page in the new segment.

If the selected free page holds a valid prefix cache entry, allocating it evicts that entry from the GPU KV pool.
Existing systems such as vLLM~\cite{kwon2023vllm} allocate free pages in least-recently-used (LRU) order to maximize the GPU prefix cache hit rate.
Although \pname{}'s allocation policy prioritizes minimizing fragmentation and may cause more evictions from the GPU prefix cache, these evictions have little impact when the evicted prefixes still hit in the host prefix cache~\cite{gao2024cachedattention,qin2025mooncake,yu2025pensieve,xie2026strata}.
\noindent
\textbf{KV segment allocation.}
To allocate a new KV segment, \pname{} pops a segment from the free segment list and triggers background segment compaction if the remaining free segments fall below a configurable threshold (2\% of total segments by default).
If the free segment list is empty, \pname{} checks the GPU KV pool utilization (i.e., the percentage of allocated KV pages).
When utilization is below a threshold (95\% by default), there are enough free pages scattered across partial segments, so \pname{} triggers a stop-the-world compaction to reclaim free segments.
Otherwise, the GPU KV pool lacks sufficient capacity, and the segment allocation fails.


\noindent
\textbf{KV segment recycling.}
\pname{} introduces a new \textit{segment recycling} operation,
which reclaims specified KV segments by migrating their valid KV pages into other segments and freeing the emptied segments.
This is useful in two cases: (1) in layer-pipelined prefetching (\S\ref{sec:design:layer_pipeline}), after computing a layer, \pname{} must reclaim segments that contain both unselected KV pages to evict and selected pages to retain for future drafting,
and (2) KV segment compaction uses it as a helper function.

To recycle a segment, \pname{} first allocates destination pages in other segments, and then starts a background thread that invokes a dedicated GPU kernel to migrate the valid pages.
Upon finishing migration, the kernel checks a page-in-use bitmap to see whether any migrated source pages are still being used by any ongoing attention operations.
If not, it updates the page tables, and the old pages and segments are freed; otherwise, the recycling thread is put to sleep to defer the page deallocation.
\pname{} hooks each attention operation to lock its required pages in the page-in-use bitmap before computation starts, and to release them and signal any sleeping recycling thread upon completion.
Once awakened, the thread updates the page tables and frees the old pages and segments.
This hook incurs negligible overhead.


\noindent
\textbf{KV segment compaction.}
When a segment compaction is triggered, \pname{} queries the partial segment list to select candidate segments, starting from the least utilized segment until the free segment count reaches a threshold (by default, 3\% of total segments for background compaction and 1\% for stop-the-world compaction).
Each candidate is compacted via the segment recycling operation.
In practice, segment compaction is rarely triggered (about once every 2,000 model forward steps in our evaluation) for two reasons.
First, \pname{}'s KV page allocation policy packs pages into the most utilized partial segments first, minimizing fragmentation.
Second, during layer-pipelined KV prefetching (\S\ref{sec:design:layer_pipeline}), \pname{} proactively invokes segment recycling to compact segments incrementally, rather than leaving fragmented segments behind and waiting for stop-the-world compactions.

\noindent
\textbf{Host KV cache pool management.}
To enable large DMA transfers, both host-side source KV pages and GPU-side destination KV pages must be contiguous.
For the GPU KV cache pool, \pname{} achieves this with KV segments.
For the host KV cache pool, \pname{} achieves this by integrating vLLM's native prefix caching system~\cite{kwon2023vllm,vllm2026offloading}. 

\begin{figure}[t]
    \centering
    \includegraphics[width=0.99\linewidth]{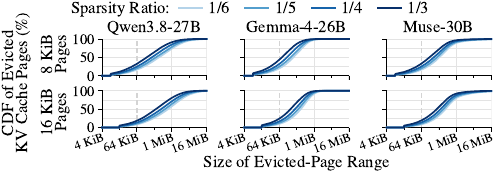}
    \vspace{-3ex}
    \caption{CDF of evicted pages over the size of the evicted-page range they belong to. The pages evicted by sparse attention tend to cover consecutive tokens within each request.}
    \label{fig:evicted_segments}
    \vspace{-2ex}
\end{figure}

This works well for two reasons.
First, the KV cache pages evicted by sparse attention tend to cover consecutive tokens of a request~\cite{yuan2025nsa,jiang2024minference}.
As shown in Fig.~\ref{fig:evicted_segments}, across all three models, most evicted pages (over 60\% with 8\,KiB pages and over 80\% with 16\,KiB pages) lie in contiguous evicted-page ranges of at least 64\,KiB per layer.
Second, the host prefix cache organizes consecutive tokens into large \textit{KV chunks}, storing multiple KV pages contiguously per chunk.
Consequently, the evicted KV pages will remain contiguous in the host KV cache pool.

To simplify management, we set the GPU KV segment size to the host KV chunk size (256 tokens by default, or 256\,KiB--1\,MiB per layer for LLMs in Table~\ref{tab:models}), so contiguous evicted pages within a host chunk can be merged and copied directly into a GPU KV segment.
Because this default size is already large enough to saturate host-GPU link bandwidth (Fig.~\ref{fig:page_size_tradeoff}), tuning it further brings little benefit.

\vspace{-0.8ex}
\subsection{Bandwidth-Aware Request Scheduling}
\label{sec:design:schedule}
\vspace{-0.2ex}

To spread KV fetch traffic across the draft-verify iteration, \pname{} adopts a \textit{mixed draft-verify schedule}~\cite{zhao2026accelerating}.
Because self-speculative decoding uses the target model itself as drafter, we can draft and verify different requests in the same forward pass:
in each \textit{mixed draft-verify step}, the model drafts a token for some requests while verifying the draft tokens of others.

However, finding the optimal schedule is challenging because it depends on interacting factors:
each request's context length, sparsity ratio, and draft length $\gamma$, as well as the mix of drafting and verifying requests in each step.
Below, we first discuss how we determine the optimal draft-verify schedule for a given $\gamma$, and then how we select the optimal $\gamma$.




\noindent
\textbf{Bandwidth-aware scheduling policy.}
To best overlap GPU computation with KV fetching, we must balance compute and fetch time in each mixed draft-verify step.
A simple round-robin policy~\cite{zhao2026accelerating} that takes turns to verify requests in a batch cannot work: since requests have different KV cache sizes, round-robin causes imbalanced KV fetch traffic across steps.

We formulate this problem as a longest-processing-time-first (LPT) problem~\cite{graham1969bounds}.
In a draft-verify iteration of $\gamma+1$ steps (for draft length $\gamma$), each request drafts in $\gamma$ steps and verifies in one.
Relative to a step in which all requests draft, switching a request to verify adds KV fetch time and extra verification compute, leaving a \textit{net fetch time} (KV fetch time minus extra compute) that must be hidden by the original compute time of that step.
Because the all-drafting compute time is identical across the $\gamma+1$ steps, \pname{} treats the steps as identical bins and the requests assigned to verify (\textit{verifying requests} in short) as jobs sized by their net fetch time. A step's \textit{load} is the total net fetch time of the verifying requests (the exposed KV fetch time) in this step.
Following LPT, \pname{} sorts requests in descending order of net fetch time and greedily assigns each job to the least-loaded step.

This LPT formulation relies on two assumptions.
First, compute and KV fetch times are estimated using lightweight performance models (see below).
Second, the extra compute time added by a verifying request depends only on the request itself (its context and draft lengths), not on which step it is assigned to. This approximation is supported by our profiling across models, context lengths, draft lengths, and batch sizes.


\noindent
\textbf{Latency model of mixed draft-verify steps.}
We model the compute time of a step as a fixed cost plus each request's cost: a drafting request's cost is linear in its sparse KV subset size, while a verifying request's cost is linear in its verified token count ($\gamma+1$) times its context length.
We fit the linear coefficients via non-negative least squares by profiling diverse request mixes, draft lengths, and context lengths (8\%--17\% error on held-out validation), and continuously recalibrate them at runtime.
We model KV fetch time as the KV fetch traffic divided by the measured peak host-to-GPU link bandwidth, which \pname{} nearly reaches in practice (Fig.~\ref{fig:abalation_bw}).

\noindent\textbf{Drafting accuracy model.}
The draft length $\gamma$ is critical to end-to-end performance.
A short $\gamma$ fails to amortize the KV cache loads, whereas a long $\gamma$ wastes compute on rejected draft tokens.
To determine the optimal $\gamma$, we develop a drafting accuracy model to predict the acceptance length for any $\gamma$.
For a given LLM, we profile different sparsity ratios with a maximum $\gamma$ of 63 (sufficient for H100 NVL) and measure the acceptance rate at each of the 63 draft positions.
Based on the acceptance rates, we compute the expected number of accepted tokens for any $\gamma \leq 63$~\cite{leviathan2023fast}.
At runtime, \pname{} refines the profiled acceptance rates with each verification, using an exponential moving average to adapt to the workload.
In total, the one-time offline profiling for both the step latency and drafting accuracy models is acceptable ($\approx$20 minutes per LLM).

\begin{figure}[t]
    \centering
    \includegraphics[width=0.98\linewidth]{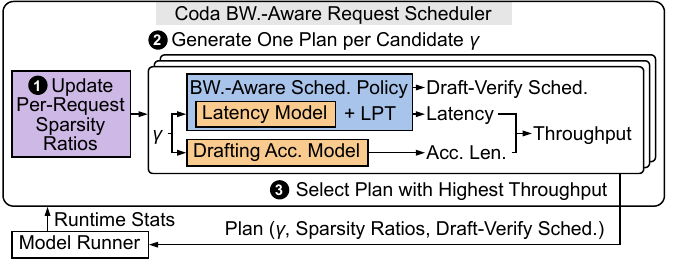}
    \vspace{-2.8ex}
\caption{\pname{}'s request scheduler workflow.}
    \label{fig:scheduler}
    \vspace{-3.5ex}
\end{figure}

\noindent
\textbf{Request scheduler workflow.}
Fig.~\ref{fig:scheduler} illustrates the workflow of \pname{}'s request scheduler.
The scheduler is triggered when a new request is admitted into the batch, a running request finishes, or periodically (every 256 mixed draft-verify steps by default).
It runs in an asynchronous CPU process to generate a plan off the critical path.
The plan consists of per-request sparsity ratios used for drafting, the draft length, and the mixed draft-verify schedule.
The model runner continuously executes the active plan until an updated one arrives.

The scheduler generates a plan in three steps.
First, it adjusts each request's sparsity ratio (initialized to 20\%) by $+1\%$ if its monitored acceptance length is below the batch average and $-1\%$ otherwise.
It then rescales all ratios proportionally, with a floor of 15\%, so that the sparse KV subsets of all requests fill the GPU KV cache available for drafting (\circleo{1}).
Second, it evaluates a preconfigured set of candidate $\gamma$ values.
For each $\gamma$, it invokes the bandwidth-aware scheduling policy and step latency model to build a draft-verify schedule and estimate its step latencies, while querying the drafting accuracy model for each request's expected acceptance length.
From each candidate plan's expected generated tokens and iteration latency, the scheduler computes the predicted token generation throughput (\circleo{2}).
The plan with the best throughput is selected and dispatched to the model runner (\circleo{3}).

\noindent
\textbf{Adapting to different concurrency levels.}
When a batch's full KV cache fits in GPU memory, \pname{} offloads no requests.
Otherwise, \pname{} offloads just enough requests so that the drafting KV cache of the entire batch fits in GPU memory.
For any non-offloaded request, \pname{} simply sets its predicted KV fetch time to zero and emits no KV fetch operations, reusing the above scheduler workflow.







\vspace{-1.5ex}
\subsection{Layer-Pipelined KV Prefetching}
\vspace{-1ex}
\label{sec:design:layer_pipeline}

\begin{figure}[t]
    \centering
    \includegraphics[width=0.93\linewidth]{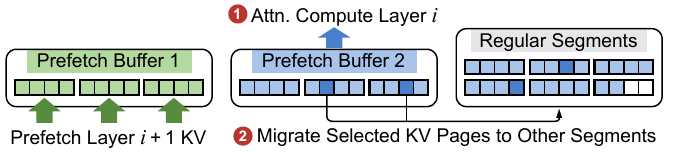}
    \vspace{-2.5ex}
\caption{Layer-pipelined KV cache prefetching.}
    \label{fig:pipeline_prefetch}
    \vspace{-2.5ex}
\end{figure}

To hide host-to-GPU KV transfer latency, a straightforward approach is to prefetch all layers' required KV cache upfront before a step with verifying requests starts~\cite{yao2026vericache}.
However, this requires a large prefetch buffer that shrinks the GPU KV pool, limiting batch size and throughput.
For example, prefetching the evicted KV cache of all layers together for one 128K-token Qwen3.8-27B request (at a 20\% sparsity ratio) takes a 6.4\,GiB buffer, over 25\% of the GPU KV cache pool on an H100 NVL.


To minimize required prefetch buffer size, we develop \textit{layer-pipelined KV prefetching} (Fig.~\ref{fig:pipeline_prefetch}).
The prefetcher maintains a double buffer in GPU memory. Each buffer consists of preallocated KV cache segments sized to hold the maximum single-layer evicted KV cache across mixed draft-verify steps (e.g., 410 segments, or 410\,MiB for the 128K-token Qwen3.8-27B request).
The prefetcher requests segments from or returns segments to the KV cache manager, so that the prefetch buffer size adapts to the workload.

Within each mixed draft-verify step, \pname{} prefetches the evicted KV cache for layer $i+1$ into one buffer while the GPU computes layer $i$ using the other.
Our request scheduler (\S\ref{sec:design:schedule}) balances the compute and fetch times so that layer computation hides prefetch latency with best effort.
When a step contains no verifying requests, \pname{} uses both buffers to prefetch for the next step containing verifying requests.

After finishing a layer's computation (\circlek{1}) during verification, sparse attention selects a subset of KV pages to retain for future drafting, while the remaining pages can be evicted.
Before reusing the buffer for a subsequent prefetch, \pname{} migrates newly selected pages residing in the buffer to regular segments in the GPU KV pool (\circlek{2}).
It performs this migration via a specialized segment recycling operation that follows normal segment recycling (\S\ref{sec:design:kvsys}), except that it retains the emptied segments in the prefetch buffer rather than freeing them.
We do not pipeline page migration as a third stage alongside computation and prefetching.
Doing so requires a larger prefetch buffer and extra synchronization complexity but offers little benefit because verification compute already saturates GPU SMs, leaving little room for the migration kernel to run simultaneously.
Even without pipelining, migration incurs negligible overhead: because KV cache pages previously evicted by sparse attention are likely to remain unimportant~\cite{wu2025tokenselect,zhang2023h2o}, only a few pages require migration in practice (3.5\% of pages on average).



\vspace{-1.8ex}
\subsection{Implementation Details}
\label{sec:impl}
\vspace{-0.6ex}

We implement \pname{} within vLLM \texttt{v0.30.0}.
Its core logic (e.g., log-structured KV manager, KV prefetcher, and request scheduling) lives in self-contained files, which are hooked into vLLM through about 1.3K lines of Python.
Another 0.5K lines modify FlashAttention-4's kernels to implement Vegas~\cite{yue2026vegas}.

\noindent\textbf{Log-structured KV cache manager.}
We implement the KV cache manager in 11.7K lines of Python and 0.8K lines of C++.
It wraps vLLM's \texttt{KVCacheManager} class, reuses its \texttt{FreeKVCacheBlockQueue} as the free page list, and exposes the same interface.
The partial segment list is implemented in C++.
The page migration kernel is written in Triton~\cite{tillet2019triton}.

\noindent\textbf{Bandwidth-aware request scheduler.}
We implement the scheduler in 4.1K lines of Python and 1.2K lines of C++.
It is triggered three times per second on average, mostly when a new request starts or a running request finishes.
Each time the scheduler is triggered, it generates a new plan, considering candidate draft lengths $\gamma \in \{3, 7, 11,\ldots, 63\}$.
Plan generation is parallelized with OpenMP~\cite{dagum1998openmp}, and takes 32.4\,ms on average.

\noindent\textbf{Layer-pipelined KV cache prefetcher.}
We implement the prefetcher in 3.9K lines of Python and 0.7K lines of C++.
A C++ thread finds contiguous page ranges in host memory and issues each range as one DMA transfer on a dedicated CUDA stream, asynchronously from vLLM's Python code.
To inject the wait operations required by the prefetcher, \pname{} wraps vLLM's \texttt{impl.forward} of each full-attention layer. 
\noindent\textbf{Use of AI agents.}
After prototyping \pname{}, we used Claude Opus 5.5 and Claude Fable 5.2 to diagnose and optimize its performance, including several CUDA kernels for KV cache management and memory optimizations.
We manually reviewed and tested all the AI-generated code.

\vspace{-2ex}
\section{Evaluation}
\vspace{-0.6ex}

\begin{table}[t]
\centering
\small
\setlength{\abovecaptionskip}{3.2pt}
\setlength{\aboverulesep}{0.5pt}
\setlength{\belowrulesep}{1.5pt}
\renewcommand{\arraystretch}{0.95}
\caption{LLMs used in our evaluation.
KV/token: KV cache size per token of each full-attention layer in BF16.}
\label{tab:models}
\setlength{\tabcolsep}{5pt}
\begin{tabular}{lccc}
\toprule
Model & Type & \# Attention layers & KV/token \\
\midrule
Qwen3.8-27B~\cite{qwen38} & Dense & GDN:Full = 48:16 & 4\,KiB \\
Gemma-4-26B~\cite{gemmateam2026gemma4} & MoE & SWA:Full = 25:5 & 4\,KiB \\
Muse-30B~\cite{museglimmerteam2026museglimmer30b} & Dense & SWA:Full = 39:13 & 1\,KiB \\
\bottomrule
\end{tabular}
\vspace{-2.5ex}
\end{table}


\vspace{-1ex}
\subsection{Experimental Setup}
\label{sec:eval:setup}
\vspace{-0.2ex}


\noindent\textbf{Testbed.}
Our testbed has a server with two 32-core AMD EPYC 9334 CPUs, 1.5\,TB of DDR5 host memory, and two NVIDIA H100 NVL GPUs (94\,GB) connected via NVLink.
Each GPU connects to the host through a PCIe 5.0 x16 link.

\noindent\textbf{LLMs.}
Our evaluation uses three LLMs (see Table~\ref{tab:models}) that represent different model families, feed-forward network types (dense and MoE), and attention architectures (sliding-window attention (SWA) and GatedDeltaNet (GDN)~\cite{yang2025gated}).
Sparse attention is only applied to the full attention layers of these LLMs during drafting.
For GDN layers, \pname{} sets the GPU KV segment size equal to the size of a recurrent state block, so that each state block is allocated as exactly one segment.
For SWA layers, it reserves a fixed number of segments for each request and reuses them as a ring buffer for the KV cache within the window.
All LLMs run in BF16.


\begin{figure*}[t]
    \centering
    \includegraphics[width=0.95\linewidth]{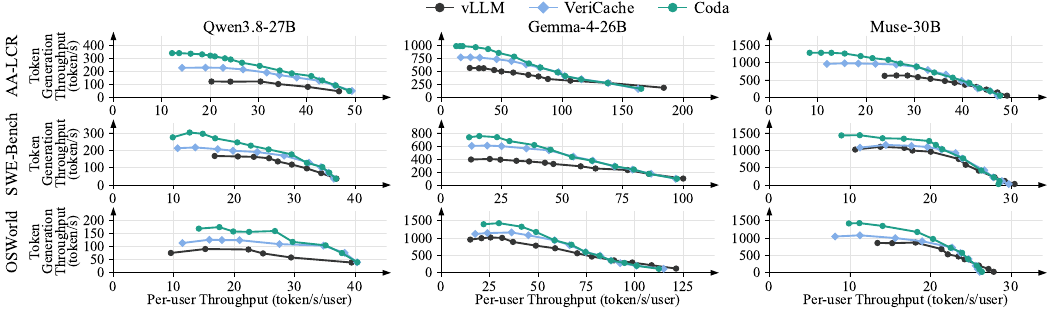}
    \vspace{-3.2ex}
    \caption{Throughput-latency trade-off measured on an H100 NVL. Per-user throughput reflects the latency users experience.}
    \label{fig:eval_main}
    \vspace{-3ex}
\end{figure*}

\noindent\textbf{Baselines.}
As \pname{} is lossless, we compare it only against lossless baselines.
All systems are implemented in vLLM \texttt{v0.30.0} with its native CPU KV cache offloading enabled for prefix caching, and use FlashAttention-4 as the attention backend to support Gemma-4-26B. 
The baselines are:

\begin{itemize}[leftmargin=*, nosep, topsep=1pt, itemsep=0pt]
\item \textbf{vLLM~\cite{kwon2023vllm}:} vLLM with its default configurations.

\item \textbf{VeriCache~\cite{yao2026vericache}:}
The SOTA KV cache offloading system that uses speculative decoding to make existing KV cache compression methods (i.e., sparsity and quantization) lossless: it keeps a copy of the full KV cache in host memory and inserts periodic verification steps that load this copy to verify the tokens. 
See \S\ref{sec:related} for a detailed description.
For a fair comparison, we equip it with the SOTA sparse attention as described in Vegas~\cite{yue2026vegas} and \pname{}'s scheduler.

\end{itemize}

\noindent\textbf{Workloads.}
We use single-turn QA and agentic workloads:

\begin{itemize}[leftmargin=*, nosep, topsep=1pt, itemsep=0pt]
\item \textbf{Single-turn QA.} We use AA-LCR~\cite{aalcr} (LCR), a reasoning benchmark over long documents.
Requests average 107K, 107K, and 94K input tokens and 2.2K, 3.5K, and 2.7K output tokens for Qwen, Gemma, and Muse, respectively. To minimize the interference from prefill, we warm up the CPU prefix cache with the inputs of all requests (the resulting prefix cache hit rate is $\geq$99.3\%). 

\item \textbf{Agentic workloads.} We use SWE-Bench Pro V2 Hard~\cite{dan2026swe} (SWE-Bench) and OSWorld 2.0~\cite{yuan2026osworld2} (OSWorld), which represent coding and general computer use, respectively.
For each, we use the agent provided by the benchmark.
OSWorld's context also includes screenshots, each encoded as 2040, 266, and 2693 visual tokens for Qwen, Gemma, and Muse, respectively.
Table~\ref{tab:agentic_stats} lists workload statistics.
All systems run with prefill-decode disaggregation~\cite{zhong2024distserve} on two H100 GPUs, one for prefill and one for decoding.

\end{itemize}

\begin{table}[t]
\centering
\small
\setlength{\abovecaptionskip}{3.2pt}
\setlength{\aboverulesep}{0.5pt}
\setlength{\belowrulesep}{1.5pt}
\renewcommand{\arraystretch}{0.90}
\caption{Agentic workload statistics, shown as average / 95th percentile.
Input/step: tokens that must be prefilled at each step, assuming perfect prefix caching.
Output/step: output tokens per step. Final context: context length at task end.
}
\label{tab:agentic_stats}
\vspace{1pt}
\setlength{\tabcolsep}{1pt}
\begin{tabular}{w{l}{7ex} w{c}{10ex} w{c}{13ex} w{c}{13ex} w{c}{13ex}}
\toprule
Model & Steps & Input/step & Output/step & Final context \\
\midrule
\multicolumn{5}{c}{SWE-Bench Pro V2 Hard~\cite{dan2026swe}} \\
Qwen  & 75 / 148 & 0.7K / 3.2K & 0.8K / 3.2K & 110K / 159K \\
Gemma & 92 / 214 & 0.5K / 4.0K & 0.7K / 3.5K & 120K / 262K \\
Muse  & 106 / 196 & 0.4K / 2.3K & 0.3K / 1.1K & 72K / 108K \\
\midrule
\multicolumn{5}{c}{OSWorld 2.0~\cite{yuan2026osworld2}} \\
Qwen  & 134 / 215 & 7.4K / 43.5K & 1.7K / 6.3K & 164K / 262K \\
Gemma & 148 / 500 & 1.3K / 8.2K & 1.3K / 8.2K & 52K / 85K \\
Muse  & 299 / 500 & 5.5K / 31.5K & 0.3K / 1.5K & 75K / 104K \\
\bottomrule
\end{tabular}
\vspace{-3ex}
\end{table}

\noindent\textbf{Methodology.}
We evaluate each system under controlled concurrency~\cite{aa2026slt,nvidia2026nimbench,semianalysis2026agentx}, i.e., a fixed number of in-flight requests (or agent sessions).
At a given concurrency, we measure \emph{token generation throughput}, the number of output tokens the serving system generates per second, and \emph{per-user throughput}, the average number of output tokens generated per second for each request (or agent session), which reflects the latency users experience.
We increase the concurrency from 1 until generation throughput saturates or drops, and plot one point per tested concurrency, forming a curve that shows the trade-off between throughput and latency.
A better serving system pushes this curve toward the upper right, i.e., it achieves higher total generation throughput at the same per-user throughput.

\vspace{-1.2ex}
\subsection{End-to-End Performance}
\label{sec:eval:main}
\vspace{-0.2ex}

\begin{figure}[t]
    \centering
    \includegraphics[width=0.98\linewidth]{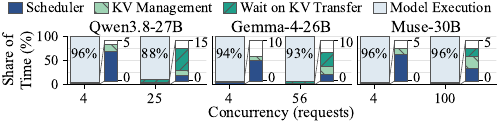}
    \vspace{-3.1ex}
    \caption{Latency breakdown of \pname{} serving AA-LCR.}
    \label{fig:latency_breakdown}
    \vspace{-1.5ex}
\end{figure}

\begin{figure}[t]
    \centering
    \includegraphics[width=0.98\linewidth]{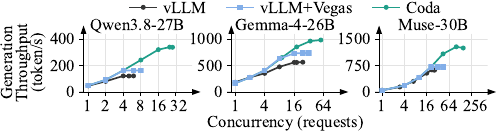}
    \vspace{-2.8ex}
    \caption{Generation throughput of vLLM, vLLM+Vegas, and \pname{} serving AA-LCR on an H100 NVL.}
    \label{fig:abalation_vegas}
    \vspace{-1.5ex}
\end{figure}

As shown in Fig.~\ref{fig:eval_main}, \pname{} achieves 1.30$\times$--2.79$\times$ the maximum token generation throughput of vLLM,  
by sustaining 1.25$\times$--5.13$\times$ as many concurrent requests as vLLM.
A larger KV cache size per request limits vLLM's batch size, increasing this gain.
Therefore, the gain is largest for Qwen (1.81$\times$--2.79$\times$), whose KV cache takes 64\,KiB per token across all full-attention layers, the most in the three LLMs.
Across workloads, the gain grows with average context length during decoding.
It is therefore generally highest on LCR, whose requests decode with about 100K tokens of context throughout, whereas agentic sessions start short and reach long contexts only near their end.

Compared to VeriCache, \pname{} improves the maximum token generation throughput by 23\%--48\%.
This is because \pname{} loads only the evicted KV cache rather than the full KV cache from host memory, moving 14\%--24\% less data over PCIe.
It also prefetches one layer at a time rather than all layers at once, requiring a much smaller prefetch buffer.
Both advantages matter most for Qwen, because (1) its serving is PCIe link-bound at high concurrency (see Fig.~\ref{fig:abalation_bw}) and (2) it has the largest KV cache per token, so VeriCache's prefetch buffer is 5.3\,GB larger, shrinking the GPU KV pool by 23\%.

At low concurrency, the KV cache fits in GPU memory, so \pname{} does not offload it (see \S\ref{sec:design:schedule}) and performs similarly to vLLM.
VeriCache, which we equip with \pname{}'s scheduler, behaves the same way.
\pname{} can still outperform vLLM before the KV cache exceeds the available GPU memory (for Qwen on LCR, even at a concurrency of 1),
because self-speculative decoding with sparse attention helps mitigate the HBM bandwidth bottleneck~\cite{sun2024triforce,sadhukhan2025magicdec,yue2026vegas,zhao2026accelerating}.
Our ablation study (\S\ref{sec:eval:ablation}) will further show the unique benefit of \pname{}.

\noindent\textbf{Latency breakdown.}
Fig.~\ref{fig:latency_breakdown} breaks down the latency of one decoding iteration, showing that \pname{} adds minimal overhead.
KV cache management takes less than 2\%, because compaction is rare and runs asynchronously when possible (see \S\ref{sec:design:kvsys}).
\pname{}'s scheduler overlaps most KV transfers with model execution; the longest wait (8\%) occurs for Qwen, whose serving is bound by PCIe bandwidth.
Scheduling adds less than 5\%, since it runs asynchronously.

\vspace{-1.2ex}
\subsection{Ablation Study}
\label{sec:eval:ablation}
\vspace{-0.2ex}

\begin{figure}[t]
    \centering
    \includegraphics[width=0.98\linewidth]{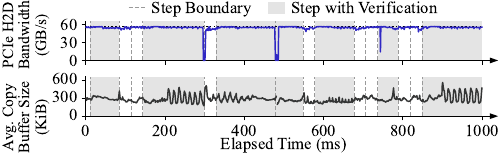}
    \vspace{-3ex}
    \caption{PCIe H2D bandwidth and average copy buffer size of \pname{} over time, with 16\,KiB KV cache pages. Shaded forward steps verify at least one request. The dotted line marks the measured peak bandwidth (57.1\,GB/s).}
    \label{fig:abalation_bw}
    \vspace{-2.5ex}
\end{figure}

\noindent\textbf{Benefit breakdown of hierarchical KV caching vs. self-speculative decoding with sparse attention.}
To determine how much of \pname{}'s
gain comes from self-speculative decoding with sparse attention (Vegas)
and how much from hierarchical KV caching,
we compare it with vLLM+Vegas, which runs Vegas in vLLM without KV offloading.
As shown in Fig.~\ref{fig:abalation_vegas}, at low concurrency, the KV cache fits in GPU memory,  and \pname{} performs close to vLLM+Vegas.
As concurrency increases, the throughput of vLLM+Vegas stops growing once the GPU KV pool is exhausted, capping its gain over vLLM at 14\%--34\%.
\pname{} instead continues to scale and achieves 33\%--112\% higher maximum token generation throughput than vLLM+Vegas, because it enables larger batch sizes.


\noindent\textbf{Benefit of \pname{}'s KV cache management.}
As shown in Fig.~\ref{fig:abalation_bw}, \pname{} efficiently utilizes PCIe bandwidth by merging small host-to-GPU KV transfers into larger ones.

\begin{figure}[t]
    \centering
    \includegraphics[width=0.98\linewidth]{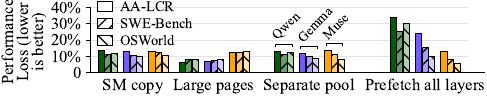}
    \vspace{-3ex}
    \caption{Performance loss (\%) in generation throughput relative to \pname{} as we apply an alternative design choice.}
    \label{fig:abalation_copy_method}
    \vspace{-2ex}
\end{figure}

To validate \pname{}'s design choice, we also examine
four alternatives for addressing the challenges of fragmented KV transfers (\S\ref{sec:moti:challenges}).
As shown in Fig.~\ref{fig:abalation_copy_method}, copying KV cache with GPU SMs (SM copy) reduces generation throughput by 11.9\% on average because it takes SMs away from computation.
Using a larger page size (64\,KiB) to saturate PCIe bandwidth (Large pages) reduces throughput by 9.2\% because larger pages lower drafting accuracy (see \S\ref{sec:moti:challenges}).
The loss is larger for Muse because its per-token, per-layer KV cache is the smallest (Table~\ref{tab:models}); hence, each 64\,KiB page holds the most tokens, and sparse attention selects at the coarsest granularity.
Another way is to keep a separate GPU KV cache pool and load the full KV cache into it (Separate pool), as prefix caching systems do when loading a cached prefix.
This design reduces generation throughput by 11.2\% on average, because it wastes link bandwidth on KV already in GPU memory.
Finally, prefetching KV of all layers at once instead of one layer at a time (Prefetch all layers) requires more memory for prefetching, which shrinks the KV cache pool and reduces generation throughput by 18.5\% on average; this loss grows with context length and with the KV cache size per token.


\vspace{-1ex}
\subsection{Sensitivity Analysis}
\vspace{-0.2ex}

\begin{figure}[t]
    \centering
    \includegraphics[width=0.98\linewidth]{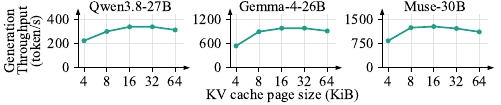}
    \vspace{-3.2ex}
    \caption{\pname{}'s generation throughput with different GPU KV cache page sizes when serving AA-LCR.}
    \label{fig:sensitivity_gpu_page}
\end{figure}

\noindent\textbf{GPU KV page size.}
As shown in Fig.~\ref{fig:sensitivity_gpu_page}, \pname{} performs best with 16\,KiB KV pages, a size that balances two costs:
larger pages lower drafting accuracy and reduce generation throughput; smaller pages lower the efficiency of the paged attention kernel and increase the time spent on KV cache management and the top-$k$ kernel of sparse attention.

\noindent\textbf{Host KV chunk size.}
\pname{}'s token generation throughput stays within 2\% of its peak for chunk sizes from 128 to 512 tokens.
Overly small chunks limit the size of host-to-GPU transfers, because \pname{} merges KV transfers only within a chunk.
Overly large chunks instead lower the prefix cache hit rate, since the partial chunk at the end of each context is excluded from prefix matching and grows with the chunk size.
We set the size of the GPU KV cache segments equal to the host KV chunk size for simplicity (\S\ref{sec:design:kvsys}).


\vspace{-1ex}
\subsection{Inference with a Separate Drafter}
\label{sec:eval:drafter}

\begin{figure}[t]
    \centering
    \includegraphics[width=0.98\linewidth]{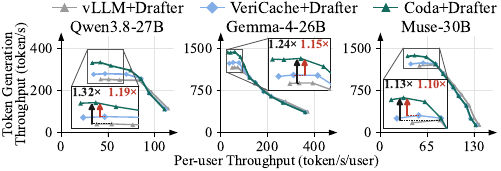}
    \vspace{-3.2ex}
    \caption{Throughput-latency trade-off when using a drafter.}
    \label{fig:eval_drafter}
    \vspace{-2ex}
\end{figure}

\begin{figure*}[t]
    \centering
    \includegraphics[width=0.98\linewidth]{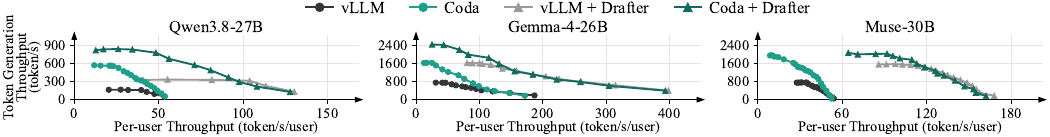}
    \vspace{-2.8ex}
    \caption{Throughput--latency trade-off measured on a GH200 Superchip. The workload is AA-LCR.}
    \vspace{-3ex}
    \label{fig:eval_gh200}
\end{figure*}

\begin{figure}[t]
    \centering
    \includegraphics[width=0.98\linewidth]{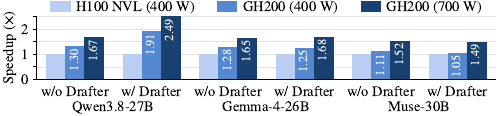}
    \vspace{-3ex}
    \caption{Benefit breakdown of \pname{} on GH200.}
    \label{fig:gh200_breakdown}
    \vspace{-3ex}
\end{figure}


To further speed up inference, \pname{} can work with standard speculative decoding, which uses a separate drafter.
This is achieved via hierarchical speculative decoding~\cite{sun2024triforce}, which nests two levels of draft-verify iterations.
In each inner iteration, the separate drafter drafts a few tokens, which the target model verifies with sparse attention.
The tokens produced by the inner iterations become the draft tokens of the outer iteration and are verified with full attention.

We evaluate this setup (\pname{}+Drafter) against vLLM with standard speculative decoding (vLLM+Drafter).
We use each model's official drafter: the built-in multi-token prediction (MTP) module~\cite{gloeckle2024mtp} for Qwen3.8-27B, and the official assistant models for Gemma-4-26B (an MTP drafter) and Muse-30B (a DFlash drafter~\cite{chen2026dflash}).
We use the recommended draft lengths for Qwen and Gemma (3 and 4, respectively); for Muse, we sweep the draft length from 1 to 15 and use 5, which maximizes generation throughput at high concurrency.


In Fig.~\ref{fig:eval_drafter}, \pname{}+Drafter achieves 1.13$\times$--1.32$\times$ the maximum generation throughput of vLLM+Drafter, by sustaining 1.20$\times$--1.81$\times$ as many concurrent requests.
The gain is smallest for Muse because its serving is the most compute-bound: its small per-token KV cache permits large batches, and verifying draft tokens from the separate drafter also packs many tokens into each forward pass.
Qwen's large per-token KV cache instead restricts vLLM+Drafter to small batches, yielding the largest gain with \pname{}.
The performance benefit of \pname{} will be larger as GPU compute power increases, which makes batch size scaling more beneficial (\S\ref{sec:eval:gh200}).
At low concurrency, the KV cache fits in GPU memory, so \pname{}+Drafter and vLLM+Drafter behave similarly.

Compared to VeriCache with the same separate drafter (VeriCache+Drafter), \pname{}+Drafter achieves 10\%--19\% higher maximum throughput.
Most of this gain comes from prefetching the KV cache one layer at a time rather than all layers at once (\S\ref{sec:design:layer_pipeline}), which reduces the GPU memory spent on prefetch buffers and enables larger batches.


\vspace{-1.8ex}
\subsection{Inference on GH200 with Faster Compute and Host-GPU Interconnect}
\label{sec:eval:gh200}
\vspace{-0.8ex}

To evaluate \pname{} with a faster host-GPU interconnect, we use an NVIDIA GH200 Superchip 
with 72 Grace CPU cores, 480\,GB host memory, and an H100 GPU with 96\,GB of HBM3.
The host and GPU are interconnected via NVLink-C2C with 450\,GB/s per direction, and we measured a peak bandwidth of 404.9\,GB/s with transfer sizes of at least 512\,KiB.
For the drafter, we use a draft length of 7 for Muse\footnote{We swept the draft length from 1 to 15 and selected 7 to maximize token generation throughput at high concurrency.}, and the same draft lengths as in \S\ref{sec:eval:drafter} for the other models.

\noindent\textbf{Generation throughput.}
\pname{}'s performance gain is larger on GH200 than on H100 NVL.
As shown in Fig.~\ref{fig:eval_gh200}, it reaches 2.16$\times$--3.44$\times$ the maximum throughput of vLLM, and with a separate drafter, 1.32$\times$--2.51$\times$ that of vLLM with the same drafter.
This is for two reasons.
First, GH200 has a higher power cap than H100 NVL (700\,W vs. 400\,W).
It computes faster (with measured GEMM peaks of 667 vs. 420 BF16 TFLOPS).
Since faster compute makes decoding more memory-bandwidth-bound, the larger batch size of \pname{} brings larger gains.
Second, with the faster interconnect, fewer drafting steps are enough to amortize the full KV cache load from host (e.g., $\gamma=28$ on average on GH200 for Qwen3.8-27B at a concurrency of 20, versus $\gamma=62$ on H100 NVL). With a smaller $\gamma$, less compute is wasted on rejected tokens.

\noindent\textbf{Benefit breakdown of faster compute and faster interconnect.}
To isolate the two factors, we cap GH200 at H100 NVL's 400\,W power limit, where it closely matches H100 NVL's peak BF16 GEMM throughput and HBM bandwidth, while retaining its faster interconnect.
As shown in Fig.~\ref{fig:gh200_breakdown}, the faster interconnect alone speeds up \pname{} by 5\%--91\%, with the largest gains on Qwen, which is bound by PCIe bandwidth on H100 NVL.
Faster compute (raising the power cap to 700\,W) further improves performance by 28\%--42\%, with the largest gains on Muse, the most compute-bound model.
Thus, \textul{\textit{\pname{} benefits from hardware improvements: faster interconnect helps most when an LLM's per-token KV cache is large, whereas faster compute helps most when it is small.}}

\noindent\textbf{Benefit of \pname{}'s KV cache management.}
\pname{}'s KV management (\S\ref{sec:design:kvsys}) remains necessary to best utilize the host-GPU link.
Because NVLink-C2C requires even larger transfer sizes ($\ge 512$\,KiB) than PCIe to reach peak bandwidth, copying scattered KV pages still incurs significant overhead.
Without \pname{}, avoiding this overhead requires either enlarging pages to at least 128\,KiB, which degrades drafting accuracy (Fig.~\ref{fig:page_size_tradeoff}) and cuts Muse's throughput by 14\%, or using SMs to copy scattered pages, which interferes with computation and reduces throughput by 18\%--24\%.
This interference is larger on GH200 than on the H100 NVL (11.9\%), because each SM computes faster with the higher power cap, so using it for copying takes more FLOPS away from model execution.
\pname{} keeps pages at 16\,KiB while merging 17.3 contiguous pages on average per DMA transfer,
sustaining 340--365\,GB/s when the link is active (84\%--90\% of the measured peak).

\vspace{-2.0ex}
\section{Discussion}
\vspace{-1.5ex}

\noindent\textbf{Impact of new and emerging hardware.} 
Following our evaluation in $\S$\ref{sec:eval:gh200}, we anticipate \pname{} will still bring benefits 
as we scale the compute capability, memory bandwidth, and host-GPU link bandwidth on GPUs.
For instance, from GH200 to GB200~\cite{nvidia_gb200} and Vera Rubin~\cite{nvidia2026verarubin}, HBM bandwidth grows from 4 to 16 and 38.5\,TB/s, while unidirectional NVLink-C2C bandwidth grows only from 450 to 900\,GB/s.
Standard PCIe bandwidth scales similarly (PCIe6 reaches only 128\,GB/s). 
 Due to the limits of physical distance and packaging density, it is unlikely that host-GPU link bandwidth will scale at the same pace as that of the HBM bandwidth\footnote{HBM sits right next to the GPU die on an interposer with short and wide buses, while host-GPU interconnect must cross board/chip boundary, its bandwidth is thus far more constrained than on-package HBM.}. 
 We still require the self-speculative decoding and hierarchical caching co-design in \pname{} to mitigate the interconnect bottleneck (\S\ref{sec:background:selfspec}).


\noindent
\textbf{Component-level co-design for LLM serving efficiency.} A variety of optimization techniques have been developed to tackle different hardware bottlenecks (e.g., HBM capacity, memory / interconnect bandwidth, and compute capacity). Many of them have become the backbone techniques in LLM inference engines today, such as  PagedAttention~\cite{kwon2023vllm}, KV cache offloading~\cite{vllm2026offloading, liu2026echo}, speculative decoding~\cite{leviathan2023fast, jie2025specache, yue2026vegas}, and sparse attention~\cite{nawrot2026sparse}. To further advance these techniques for maximizing the efficiency of GPU hardware, we realize that co-designing different components of an LLM inference engine is the key. \pname{} demonstrates that co-designing self-speculative decoding and hierarchical caching can fundamentally address the host-GPU interconnect bottleneck. As we will open source \pname{}, we hope it will motivate a widespread adoption/practice of the component-level co-design approach.

\vspace{-1.5ex}
\section{Related Work}
\label{sec:related}
\vspace{-1.5ex}


\noindent\textbf{KV cache offloading.}
Offloading KV cache to host memory is common for prefix caching~\cite{deepseek2024contextcache,nvidia2025trtllm,qin2025mooncake,liu2025lmcache,gao2024cachedattention,liu2024cachegen,yu2025pensieve,xie2026strata}, which is orthogonal to \pname{}.
Other works offload KV cache of running requests to increase effective batch size.
FlexGen~\cite{sheng2023flexgen} loads the full KV cache from host memory every decoding iteration and bottlenecks on link bandwidth.
Others~\cite{lee2024infinigen,chen2024arkvale,pan2025instattention,sun2025shadowkv,jie2025specache,chen2026retroinfer,zhang2026kvswap} reduce KV cache loading traffic via lossy KV compression at the cost of generation quality.
ECHO~\cite{liu2026echo} achieves lossless offloading for LLMs with native sparse attention (NSA), while \pname{} does not require NSA.
\pname{} enables efficient lossless KV cache offloading by co-designing self-speculative decoding and hierarchical KV caching.
Most recently, VeriCache~\cite{yao2026vericache} shared the same goal as \pname{} but used a different approach. It reuses existing prefix caching systems for KV transfer and reloads the full KV cache for every verification, wasting host-GPU link bandwidth. VeriCache also operates at the decoding iteration level and prefetches the full KV cache across all layers, wasting GPU memory.
In contrast, \pname{} rethinks the hierarchical KV cache management, reloading only evicted KV cache in a layer-pipelined manner.
It outperforms VeriCache by 1.23$\times$--1.48$\times$ as discussed in $\S$\ref{sec:eval:main}.



\noindent\textbf{Speculative decoding.}
Many variants of speculative decoding have been proposed.
Standard approaches employ a separate draft model~\cite{chen2026dflash,cheng2026dspark}, whereas self-speculative approaches draft with the target model itself via layer skipping~\cite{zhang2024draftverify,elhoushi2024layerskip}, KV quantization~\cite{tiwari2025quantspec,yao2026vericache}, or sparse attention~\cite{sadhukhan2025magicdec,sun2024triforce,chen2025rapid,ji2025specvlm,yue2026vegas,zhao2026accelerating}.
Among all of them, we find that sparse attention-based self-speculative decoding is the best fit, as it achieves long acceptance lengths, allows flexible tuning of the sparsity ratio, and inherently retains a subset of the full KV cache in GPU memory.
We co-design its draft-verify schedule with the hierarchical KV caching to unleash its potential.

\noindent\textbf{GPU memory expansion.}
Prior systems mitigate GPU memory capacity limits in an application- or algorithm-agnostic manner.
CUDA Unified Memory~\cite{nvidia2021oversubscription} relies on transparent demand paging, which stalls computation on page faults and cannot predict KV cache accesses.
Tensor-offloading systems~\cite{rhu2016vdnn,huang2020swapadvisor,peng2020capuchin,zhang2023g10,ren2021zerooffload,rajbhandari2021zeroinfinity,yuan2025teraio} offload and prefetch tensors via offline tensor lifetime analysis on static workloads (e.g., ML training).
They cannot work for LLM serving, which involves dynamic request batching and unpredictable sequence lengths.
\pname{} 
increases the effective KV cache capacity for LLM inference, by co-designing self-speculative decoding and KV cache management (i.e., KV eviction, prefetching, and page placement).



\vspace{-1.5ex}
\section{Conclusion}
\label{sec:conclusion}
\vspace{-1.5ex}

We develop \pname{}, an LLM serving system that co-designs self-speculative decoding and hierarchical KV caching across GPU and host memory for efficient, lossless long-context serving.
\pname{} improves the token generation throughput by up to 3.44$\times$, while preserving generation quality.


\newpage




\bibliographystyle{plain}
\bibliography{references}

\end{document}